%% file: main.tex
\documentclass[10pt,twocolumn,letterpaper]{article}
\usepackage{cvpr}
\usepackage{lmodern}
\usepackage{graphicx}
\usepackage{amsmath,amssymb}
\usepackage{booktabs}
\usepackage{etoolbox}
\usepackage[pagebackref,breaklinks,colorlinks,allcolors=blue]{hyperref}
\def\paperID{0000}
\def\confName{CVPR}
\def\confYear{2026}
\newcommand{\CourseArxivId}{}
\title{Budgeted Memory Updates and Selective High-Resolution Refinement\\for Few-Shot Industrial Anomaly Detection}
\author{Zicong Chen\\The Hong Kong University of Science and Technology (Guangzhou)\\\and Siyuan Yu\\The Hong Kong University of Science and Technology (Guangzhou)}
\begin{document}
\maketitle
\ifdefempty{\CourseArxivId}{}{\begin{center}\small arXiv: \CourseArxivId\end{center}}

\begin{abstract}
Few-shot industrial inspection must rank an image for rejection and localize defects using only a few normal references. We compare nearest-template difference, official AnomalyDINO, and a resolution-routed variant on six VisA categories. All three methods share the same support filenames at 1, 2, 4, and 8 shots for three seeds. Our variant scores every image at 448 pixels, screens low-score candidates at 224 before updating the 448 memory bank, and replaces maps at 896 only for images flagged by the final 448 score. In the one-shot setting, mean image AUROC is 62.66 for template difference, 94.66 for official AnomalyDINO, and 95.35 for the variant. The variant raises pixel AUROC from 97.67 to 98.46. We compare the 448 scores before and after candidate admission and rescoring. At the fixed one-shot threshold, updates lower the false-positive rate from 48.07\% to 26.46\% and reduce recall from 94.22\% to 90.17\%. Five observed errors show which defects the 448 alarm misses and where normal items still trigger 896 maps. Code and experiment details are in our \href{https://github.com/snowgoose1975/Few-Shot-Industrial-Visual-Anomaly-Detection}{public GitHub repository}.
\end{abstract}

\section{Introduction}
A product can be unusual at two distinct scales. A missing component changes the object as a whole, whereas a tiny scratch may occupy just a few pixels. A production line needs an image score to decide whether an item warrants review and an anomaly map to help an operator locate the evidence. When only one or a few defect-free examples are available, ordinary changes in texture, pose, and lighting also look novel.

We start with a nearest-template baseline. The normal image that best matches the overall appearance provides a direct reference for pixel differences. Two acceptable parts can differ in many pixels, and a small defect may contribute less to the image score than an ordinary surface change. AnomalyDINO addresses the first issue by comparing patch descriptors from a frozen DINOv2 model, but a small reference bank can still omit normal variation. Simply raising resolution on every image also increases the number of descriptors and makes memory and retrieval more expensive.

Our pilot experiments considered averaging scores and maps across 224, 448, and 896 pixels. The final study evaluates a staged policy that gives each resolution a different role. The low-resolution model screens candidates for adding normal variation to the bank. The middle resolution supplies the image ranking and alarm. High resolution supplies a new localization map for the images that alarm. We measure how bank updates change image scores and compare the resulting full-image pixel maps with those of the official model. We evaluate all three methods with identical reference selections.

\section{Related work}
MVTec AD established a benchmark with normal training images and pixel masks for test defects~\cite{bergmann2019mvtec}. PaDiM fits patch-feature distributions~\cite{defard2021padim}, while PatchCore scores patches by retrieval from a representative memory bank~\cite{roth2022patchcore}. The latter makes the choice of normal examples central to the quality and cost of the detector. DRAEM learns from simulated defects~\cite{zavrtanik2021draem}, and CutPaste constructs synthetic irregularities for self-supervised learning~\cite{li2021cutpaste}. Our memory updates use frozen representations and score unlabeled candidates without training a scoring head.

DINOv2 learns visual representations without task labels~\cite{oquab2024dinov2}. AnomalyDINO uses its patch descriptors for nearest-neighbor anomaly detection from few normal references~\cite{damm2025anomalydino}. VisionAD also studies nearest-neighbor search with vision foundation models and memory-bank design~\cite{visionad2025}. AnomalyCLIP uses object-agnostic prompts for zero-shot anomaly detection~\cite{zhou2024anomalyclip}. We focus on a paired few-shot comparison with official AnomalyDINO.

EfficientAD targets low-latency industrial inspection~\cite{batzner2024efficientad}. Our evaluation likewise tracks time and memory, with selective high-resolution inference as the primary way to limit expensive map generation. MVTec AD 2 adds difficult illumination and transparent objects~\cite{hecklerkram2026mvtecad2}. We leave evaluation under those acquisition shifts for future work. Segment Anything offers a possible source of foreground masks~\cite{kirillov2023segmentanything}. We retain AnomalyDINO's agnostic foreground settings. VisA supplies the official train/test split and segmentation masks used here~\cite{zou2022visa}.

\section{Method}
\subsection{Part 1: nearest-template difference}
Let $\mathcal{R}$ be the normal references for a particular category, shot count and seed. We convert the query to grayscale and resize its shorter edge to 448 pixels. We resize each reference to that query grid without registration. For a resized query $x$ and reference $r$ let $D_r=|x-r|$ be the pixelwise grayscale difference. The closest reference is the minimizer of the spatial mean of $D_r$ over $\mathcal{R}$. We smooth its difference map with a $5\times5$ Gaussian kernel and use the mean of its highest one percent of pixel values as the image score. Pixel evaluation restores the map to the input dimensions. This simple baseline assigns one whole-image reference before scoring, so a good match at one position does not compensate for local geometric or photometric differences elsewhere.

For each category and support selection, we compute the same score on 20 reserved normal training images. The OK/NG threshold is their 95th percentile, using the higher order statistic. This is an empirical operating point based on a small normal sample. Image AUROC uses the continuous score before the threshold is applied.

\subsection{Part 2: official AnomalyDINO}
We use the official \href{https://github.com/dammsi/AnomalyDINO}{AnomalyDINO implementation} and the pretrained \href{https://github.com/facebookresearch/dinov2}{DINOv2 ViT-S/14 weights}, with agnostic preprocessing and a shorter input edge of 448 pixels~\cite{damm2025anomalydino,oquab2024dinov2}. The normal references, with the configured rotation augmentation, supply patch descriptors. After normalization, a query patch $q$ receives the distance
\begin{equation}
 d(q;\mathcal{M})=1-\max_{z\in\mathcal{M}} q^{\mathsf T}z ,
\end{equation}
where $\mathcal{M}$ is the normal memory bank. The image score averages the highest one percent of patch distances after the configured foreground masking. For pixel evaluation we bilinearly restore the patch grid to the original image and smooth it with a Gaussian of standard deviation four pixels. Official nearest-neighbor scoring uses CPU FAISS and the backbone runs on the GPU.

\subsection{Part 3: budgeted updates and selective maps}
\begin{figure*}[t]
\centering\includegraphics[width=\textwidth]{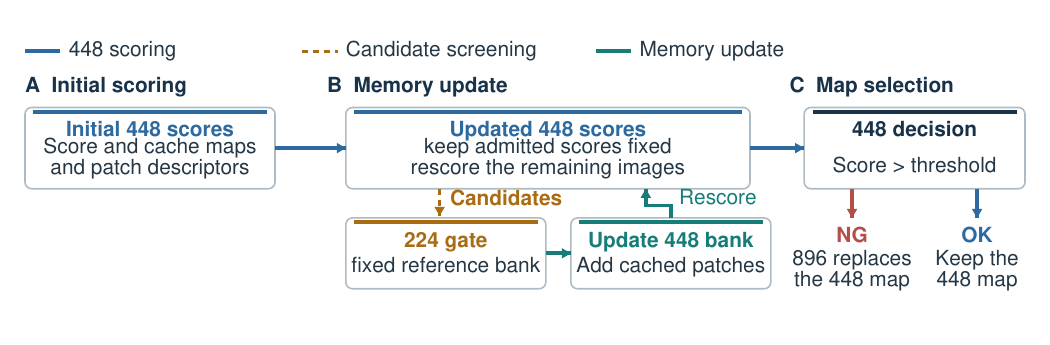}
\caption{Resolution routing. One frozen backbone operates at all three input sizes. Low-score candidates with usable foreground enter the frozen 224 gate. Each accepted item contributes cached 448 descriptors, up to one image per round for three rounds. The latest 448 score makes the final alarm. NG images alone receive replacement maps at 896.}
\label{fig:pipeline}
\end{figure*}

Figure~\ref{fig:pipeline} shows how the resolutions share the same frozen backbone. Each class starts with separate 224, 448 and 896 banks from the same selected normal reference files. At 224 and 448, we estimate fixed score thresholds from held-out normal support descriptors. With multiple supports, the held-out image cannot match patches from that same reference. At one shot, spatially held-out patches are scored against admissible support patches with overlap exclusions. The maximum held-out normal support score sets each internal threshold.

The 448 pass scores all items and caches their foreground descriptors. In each round, items with usable foreground and a current score at or below the 448 threshold are considered in increasing order of score. An item enters only if it also passes the fixed 224 gate. At most one item per category is admitted in a round, with at most three rounds and 256 cached 448 descriptors added per admitted image. The 224 bank stays fixed during screening. The scores of admitted images remain fixed at intake. Remaining images receive updated 448 scores using the new keys. For a cached patch the nearest-neighbor update is the minimum of its previous distance and the distance to the new keys. Adding keys can only reduce the distance.

The latest 448 score fixes the alarm. The 896 bank is built from the original supports and is used only for alarmed images. The 896 map replaces the 448 map for those images, while all other images keep their 448 maps.

\section{Experimental protocol}
\subsection{Data, calibration, and shared support}
We use the official VisA 1cls split for candle, capsules, cashew, chewing gum, fryum, and pipe fryum. The test set has 960 unique images across the six categories. It contains both normal and anomalous images. We sort each category's normal training files by filename and reserve the first 20 for the demo threshold. They enter none of the reference banks. We save the filenames and hashes of the selected supports in a frozen manifest and use identical selections for the template, official, and improved methods. Uniform sampling without replacement uses seeds 0, 1, and 2. Within each seed, the 1-, 2-, 4-, and 8-shot sets are prefixes of the same random ordering.

The demo runs the fixed 448 feature model on a single product image. Its image alarm uses the category's reserved 20 normal images, scored against the selected normal support bank. This threshold is separate from the held-out-support thresholds used by the batch policy. The demo returns the image score, OK/NG, and a full-image heatmap.

\subsection{Evaluation scope}
Image AUROC is the primary metric. We compute it separately for each category from the pre-threshold scores. For pixel AUROC, we include all pixels of every test image. Normal images have all-zero masks, so any score on a normal image enters the negative pixel pool. The query-specific heatmaps used for presentation do not rescale scores used to calculate AUROC. For each seed, we average categories equally and report the mean and sample standard deviation of the three seed results. The per-category table retains the category means. The accompanying CSV records seed values and per-category standard deviations.

The official reference model and the template baseline score each test image independently. The improved method updates its bank using unlabeled items from the same evaluated category batch. We fix the routing rule and the one-item admission budget before evaluation. Test labels and masks are used after prediction to compute the reported metrics and review cases.

\section{Results}
\subsection{Ranking across shot counts}
\begin{figure*}[t]
\centering\includegraphics[width=\textwidth]{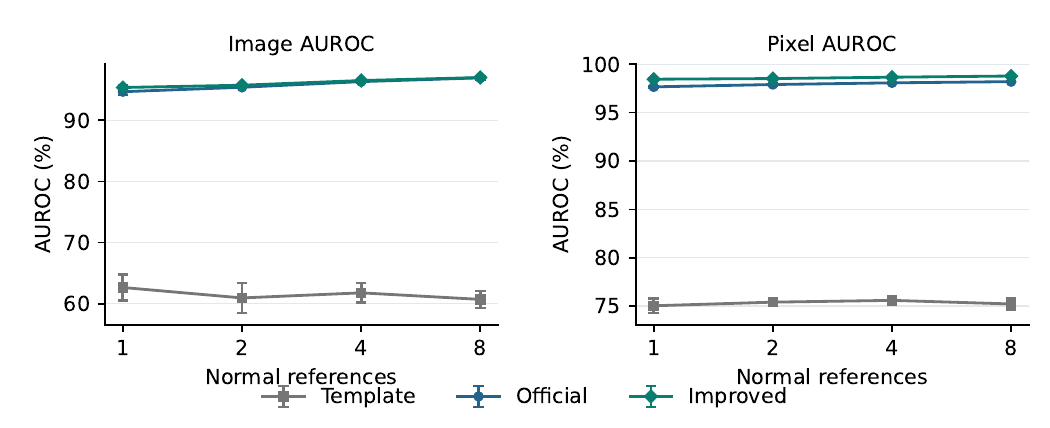}
\caption{Image and full-image pixel AUROC by number of reference images. Points are six-category macro means. Error bars show one sample standard deviation over seeds 0, 1, and 2.}
\label{fig:shots}
\end{figure*}

Table~\ref{tab:macro} and Fig.~\ref{fig:shots} compare the three methods. With one support, the template yields 62.66 image AUROC and 75.03 pixel AUROC. Additional references offer more opportunities for an overall match, but do little to correct position and appearance changes in the pixelwise comparison. Its image AUROC stays near 61--63 across the four shot counts. Official AnomalyDINO improves as the number of normal references grows, reaching 96.93 image AUROC at eight shots.

The improved model has the highest six-category means at all shot counts for both AUROC metrics. The image margins over official AnomalyDINO are 0.69, 0.34, 0.18, and 0.05 percentage points from one to eight shots. The corresponding pixel margins are 0.79, 0.62, 0.58, and 0.58 points. At eight shots, the 0.05-point image gain is smaller than the variation across the three reference seeds.

\begin{table*}[t]
\centering\small
\caption{Matched-reference results on six VisA categories. Entries are percentages, mean $\pm$ sample standard deviation over three seed-level category macros. Bold marks the largest mean within each shot and metric block. Ties at the shown precision share bold.}
\label{tab:macro}
\begin{tabular}{c@{\quad}ccc@{\quad}ccc}
\toprule
 & \multicolumn{3}{c}{Image AUROC} & \multicolumn{3}{c}{Pixel AUROC}\\
\cmidrule(lr){2-4}\cmidrule(lr){5-7}
Shot & Template & Official & Improved & Template & Official & Improved\\
\midrule
\input{tables/macro}
\end{tabular}
\end{table*}

\subsection{Per-category behavior}
Table~\ref{tab:classes} shows where the macro gains come from. For one-shot pipe fryum, the template baseline reaches a pixel AUROC close to 94 while its image ranking is near chance. A small normal pattern of high pixel scores can dominate the top-one-percent image statistic even when many defect pixels are correctly ranked above the background.

At eight shots, candle image AUROC changes from 92.94 to 92.91, with a macro image gain of 0.05 points. Chewing gum loses a small amount of pixel AUROC at each shot count.

\begin{table*}[t]
\centering\small
\caption{Category-level image and pixel AUROC in percent, averaged over seeds 0, 1, and 2. Bold marks the best displayed value among methods for the same category, shot and metric. Seed-level scores and standard deviations are in the accompanying CSV.}
\label{tab:classes}
\renewcommand{\arraystretch}{0.94}
\begin{tabular}{cl@{\quad}ccc@{\quad}ccc}
\toprule
 & & \multicolumn{3}{c}{Image AUROC} & \multicolumn{3}{c}{Pixel AUROC}\\
\cmidrule(lr){3-5}\cmidrule(lr){6-8}
Shot & Category & Template & Official & Improved & Template & Official & Improved\\
\midrule
\input{tables/categories}
\end{tabular}
\end{table*}

\subsection{Ablation: before and after bank updates}
We compare the saved 448 image scores before and after updating the bank within each improved run (Table~\ref{tab:ablation}). This comparison holds the support images, query features, input order and internal 448 threshold fixed. Before admission, the six-category macro image AUROC matches official AnomalyDINO at every shot count. The after column captures the combined effect of admission and rescoring.

At one shot, the largest effect is at the fixed threshold. The six-category macro false-positive rate drops from 48.07\% to 26.46\%, while recall falls from 94.22\% to 90.17\%. In every shot condition, memory growth leaves all scores unchanged or moves them downward. This makes fewer alarms possible under a fixed threshold, but a reduction in false alarms can come with missed defects. At eight shots, the change in recall is below a quarter of a percentage point.

Across the 12 shot/seed settings, the gate checks 273 candidates and admits 213 among 11,520 image occurrences. The gate rejects the sole checked candidate with an anomaly label. All admitted candidates are labeled normal.

\begin{table*}[t]
\centering\small
\caption{Controlled image-score ablation within the improved method. Before and after refer to the same 448 features and fixed 448 threshold, with memory updates applied only in the after column. AUROC, false-positive rate and recall are category macros in percent, averaged over three seeds. The 896 column is the fraction of test-image occurrences sent to 896.}
\label{tab:ablation}
\begin{tabular}{c@{\quad}cc@{\quad}cc@{\quad}cc@{\quad}r}
\toprule
 & \multicolumn{2}{c}{Image AUROC $\uparrow$} & \multicolumn{2}{c}{FPR $\downarrow$} & \multicolumn{2}{c}{Recall $\uparrow$} & \\
\cmidrule(lr){2-3}\cmidrule(lr){4-5}\cmidrule(lr){6-7}
Shot & Before & After & Before & After & Before & After & 896 (\%)\\
\midrule
\input{tables/ablation}
\end{tabular}
\end{table*}

At one shot, the trade-off differs by category. Across the three seeds, chewing gum's false-positive rate drops by 47.33 percentage points and recall drops by 3.00 points. For cashew, the corresponding drops are 15.33 and 9.00 points. The cost of reducing false alarms varies across categories under the same update rule.

\begin{figure*}[t]
\centering\includegraphics[width=\textwidth]{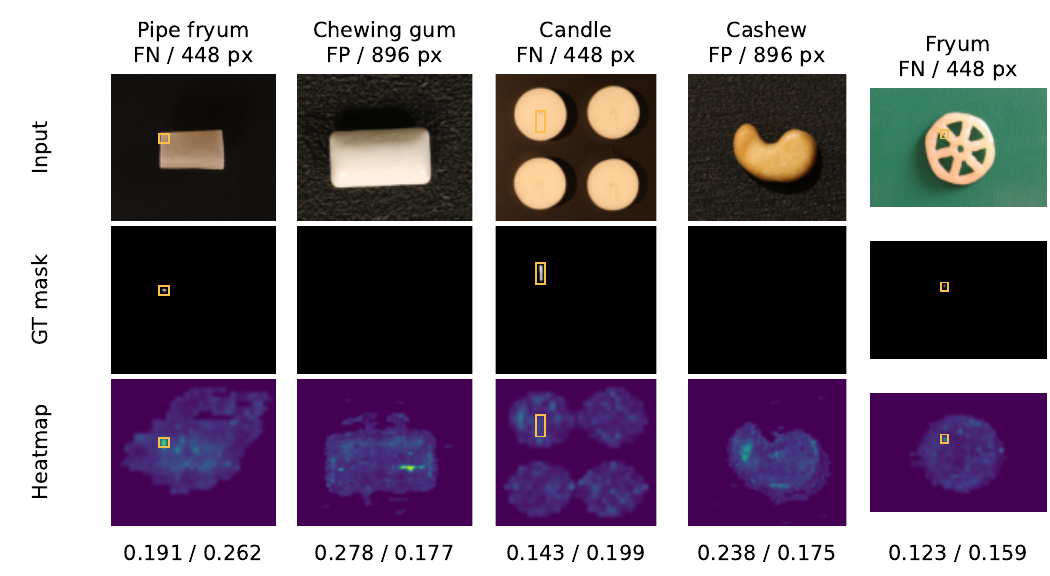}
\caption{Five difficult cases from the improved 1-shot, seed-0 run. Each column shows the input, official mask, and actual map used for evaluation. Gold boxes indicate where to look for small annotated defects. Heatmaps share a display scale. Each footer gives the 448 score and threshold. FP and FN denote false positives and false negatives.}
\label{fig:cases}
\end{figure*}

\subsection{Efficiency}
Both DINO runs use an NVIDIA RTX A6000 with four host threads. Table~\ref{tab:efficiency} reports average elapsed inference time per test image, weighted by image count across categories and seeds, and the maximum peak allocated GPU memory over those runs. Timing includes reading, preprocessing, feature extraction and scoring. The improved timing also includes candidate checking, 448 rescoring and the 896 passes taken. The table excludes initial bank construction, CPU heatmap restoration, score file writing and metric computation.

The improved implementation runs faster and allocates more GPU memory in this setup. The timing difference includes CPU FAISS retrieval in the official run and GPU PyTorch retrieval in the improved run. Peak allocated memory includes the resident model, bank construction and inference. Official memory excludes the separate threshold process. The 448 path stores extra query features and the improved variant holds banks at three resolutions, which matters when references increase. About 52--68\% of images go to 896, depending on the shot count, so these runs also show how sensitive the workload is to the alarm threshold. The lightweight CPU template takes about 12 ms per image at 1-shot seed 0, excluding map restoration and evaluation, and uses no GPU.

\begin{table}[t]
\centering\small
\caption{Measured inference time and peak allocated GPU memory on one RTX A6000. Bold marks the lower measured value in each pair.}
\label{tab:efficiency}
\begin{tabular}{crrrr}
\toprule
 & \multicolumn{2}{c}{Time (ms/img) $\downarrow$} & \multicolumn{2}{c}{Peak CUDA (MiB) $\downarrow$}\\
\cmidrule(lr){2-3}\cmidrule(lr){4-5}
Shot & Official & Improved & Official & Improved\\
\midrule
\input{tables/efficiency}
\end{tabular}
\end{table}

\subsection{Five difficult examples}
Figure~\ref{fig:cases} shows three misses and two false alarms from distinct classes in the improved 1-shot, seed-0 run. In pipe fryum, the defect lies near an edge where the 448 map responds to normal surface variation. The candle map shows little response at the marked defect, and the fryum response spreads across the object. All three scores fall below threshold. The chewing gum and cashew alarms come from the 448 scores. Their 896 maps highlight normal surface texture and contours.

\section{Discussion and limitations}
At the fixed one-shot threshold, memory updates reduce false alarms and miss more defects. The trade-off matters when reviewing a normal item and missing a defect carry different costs.

The pixel results combine the updated 448 bank and selective 896 maps. A comparison of all-448 and routed maps from the same updated bank, grouped by defect size, would measure the contribution of the 896 pass.

Admitting a defective item could reduce scores for related defects in the batch. A follow-up could vary the defect rate in a separate update stream and evaluate held-out batches with the same decision policy.

\section{Conclusion}
The routed model achieves the highest mean macro image and pixel AUROC at all four shot counts on VisA. The largest image gain is at one shot, where the bank update lowers false alarms and recall at the fixed threshold.

\clearpage
\bibliographystyle{ieeenat_fullname}
\bibliography{references}
\end{document}

%% file: tables/macro.tex
1 & 62.66$\pm$2.13 & 94.66$\pm$0.58 & \textbf{95.35}$\pm$0.34 & 75.03$\pm$0.75 & 97.67$\pm$0.13 & \textbf{98.46}$\pm$0.13\\
2 & 60.95$\pm$2.47 & 95.39$\pm$0.14 & \textbf{95.72}$\pm$0.23 & 75.40$\pm$0.28 & 97.91$\pm$0.10 & \textbf{98.53}$\pm$0.09\\
4 & 61.78$\pm$1.58 & 96.31$\pm$0.30 & \textbf{96.49}$\pm$0.21 & 75.59$\pm$0.22 & 98.08$\pm$0.07 & \textbf{98.67}$\pm$0.04\\
8 & 60.71$\pm$1.38 & 96.93$\pm$0.28 & \textbf{96.98}$\pm$0.25 & 75.22$\pm$0.63 & 98.21$\pm$0.02 & \textbf{98.79}$\pm$0.00\\
\bottomrule

%% file: tables/categories.tex
1 & Candle & 69.30 & 90.03 & \textbf{90.17} & 76.30 & 98.17 & \textbf{99.19}\\
1 & Capsules & 68.09 & 97.04 & \textbf{97.34} & 70.43 & 95.09 & \textbf{97.37}\\
1 & Cashew & 65.99 & 91.75 & \textbf{93.64} & 78.83 & 99.20 & \textbf{99.46}\\
1 & Chewing gum & 56.92 & 98.23 & \textbf{98.49} & 58.15 & \textbf{99.51} & 99.44\\
1 & Fryum & 63.33 & 95.65 & \textbf{96.35} & 71.96 & 95.42 & \textbf{96.37}\\
1 & Pipe fryum & 52.32 & 95.29 & \textbf{96.12} & 94.53 & 98.63 & \textbf{98.93}\\
\midrule
2 & Candle & 70.61 & 90.85 & \textbf{91.02} & 78.96 & 98.29 & \textbf{99.02}\\
2 & Capsules & 66.28 & 98.27 & \textbf{98.57} & 70.66 & 95.43 & \textbf{97.56}\\
2 & Cashew & 62.21 & 94.05 & \textbf{95.05} & 77.88 & 99.26 & \textbf{99.49}\\
2 & Chewing gum & 52.96 & 98.51 & \textbf{98.60} & 59.49 & \textbf{99.54} & 99.44\\
2 & Fryum & 61.88 & 95.27 & \textbf{95.71} & 70.72 & 96.08 & \textbf{96.68}\\
2 & Pipe fryum & 51.77 & 95.37 & \textbf{95.41} & 94.72 & 98.87 & \textbf{98.95}\\
\midrule
4 & Candle & 70.16 & 92.04 & \textbf{92.08} & 77.99 & 98.37 & \textbf{99.08}\\
4 & Capsules & 67.49 & 98.59 & \textbf{98.82} & 71.25 & 95.62 & \textbf{97.79}\\
4 & Cashew & 62.17 & 95.03 & \textbf{95.56} & 76.60 & 99.34 & \textbf{99.53}\\
4 & Chewing gum & 53.65 & 98.46 & \textbf{98.61} & 59.18 & \textbf{99.55} & 99.44\\
4 & Fryum & 65.07 & 96.71 & \textbf{96.75} & 73.32 & 96.57 & \textbf{97.05}\\
4 & Pipe fryum & 52.17 & 97.05 & \textbf{97.12} & 95.19 & 99.05 & \textbf{99.11}\\
\midrule
8 & Candle & 62.85 & \textbf{92.94} & 92.91 & 78.35 & 98.48 & \textbf{99.16}\\
8 & Capsules & 66.17 & 99.02 & \textbf{99.07} & 71.50 & 95.80 & \textbf{97.97}\\
8 & Cashew & 60.75 & 95.60 & \textbf{95.70} & 73.40 & 99.36 & \textbf{99.53}\\
8 & Chewing gum & 56.09 & 98.85 & \textbf{98.87} & 59.87 & \textbf{99.53} & 99.41\\
8 & Fryum & 62.59 & 97.49 & \textbf{97.51} & 72.73 & 96.94 & \textbf{97.38}\\
8 & Pipe fryum & 55.81 & 97.68 & \textbf{97.83} & 95.46 & 99.15 & \textbf{99.29}\\
\bottomrule

%% file: tables/ablation.tex
1 & 94.66 & \textbf{95.35} & 48.07 & \textbf{26.46} & \textbf{94.22} & 90.17 & 68.02\\
2 & 95.39 & \textbf{95.72} & 13.07 & \textbf{6.24} & \textbf{81.56} & 79.11 & 52.01\\
4 & 96.31 & \textbf{96.49} & 16.33 & \textbf{12.63} & \textbf{86.00} & 84.50 & 57.33\\
8 & 96.93 & \textbf{96.98} & 13.07 & \textbf{11.89} & \textbf{86.94} & 86.72 & 58.47\\
\bottomrule

%% file: tables/efficiency.tex
1 & 352.5 & \textbf{212.3} & \textbf{120.5} & 304.7\\
2 & 691.0 & \textbf{166.1} & \textbf{120.5} & 425.6\\
4 & 1299.2 & \textbf{192.3} & \textbf{120.5} & 759.0\\
8 & 2002.7 & \textbf{192.0} & \textbf{120.5} & 1425.8\\
\bottomrule